\documentclass[conference]{IEEEtran}
 
\usepackage{graphicx}
\usepackage{amsmath,amssymb}
\usepackage{booktabs}
\usepackage{cite}
\usepackage[hidelinks]{hyperref}
 
\begin{document}
 
\title{\vspace{0.25in}Gaze-Aware VLMs for Object Grounding in Human-Robot Interaction}
 
\author{Kexin Liu\textsuperscript{1}\quad Makayla Chang\textsuperscript{1}\quad Joseph Zhang\textsuperscript{1}\quad Lesong Jia\textsuperscript{1}\quad Changliu Liu\textsuperscript{2}\quad Na Du\textsuperscript{1}*%
\\
\normalsize \textsuperscript{1}University of Pittsburgh, Pittsburgh, PA 15260 \quad \textsuperscript{2}Robotics Institute, Carnegie Mellon University, Pittsburgh, PA 15213\vspace{-0.15in}}
 
\maketitle
\thispagestyle{plain}\pagestyle{plain}

\section*{Introduction}
 
Embodied robots are increasingly entering homes, hospitals, and assistive settings, where they must interpret natural instructions from non-expert users. Such instructions are often underspecified and accompanied by behavioral cues such as pointing and gaze; for example, a user may say \emph{``Could you clean that?''} while looking at a vase~\cite{ref20,ref24}. Correctly identifying the intended referent and the task of object grounding is therefore essential for safe and fluent human-robot interaction. Vision-language models (VLMs) are widely used for embodied reasoning, but they mainly interpret visual observations and do not directly exploit the structured behavioral signals, such as precise gaze direction or hand pose, that are already available from a robot's sensors. Using these cues could sharpen grounding, though careless integration can add noise and hurt recognition instead.
 
Jia et al.~\cite{ref20} found that, of the behavioral cues they examined, gaze was the only one that reliably localized the target, which makes it especially useful for resolving ambiguous references. Prior work has explored feeding gaze into vision-language-based grounding~\cite{ref24, ref31}, but existing systems often run gaze through a separate module whose output must then be re-aligned with the VLM, adding complexity and error. They are also usually tested under narrow variation in gaze behavior, object layout, and camera view. It therefore remains unclear how best to give a VLM access to gaze, which design choices matter most, and whether any of them survive a change of environment.
 
To address these gaps, we investigate how gaze can be directly integrated into VLM-based object grounding and which design choices best support accurate target inference across virtual and physical settings. Our work provides a systematic evaluation of gaze-aware grounding strategies, introduces a hybrid integration approach, and examines the transferability of virtual-environment adaptation to physical interaction.
 
\section*{Methods}
 
Our training data come from the interaction dataset of Jia et al.\cite{ref20}, which records speech, hand trajectories, head motion, gaze, and target/distractor positions but no scene images, the main visual input a VLM needs. We therefore developed a Unity-based reconstruction pipeline that replays each interaction, animates an avatar through inverse and forward kinematics, and renders user-, robot-, and distributed-view cameras. Gaze locations are recovered by raycasting onto scene colliders and projecting the resulting 3D intersections into each camera view. This process yielded $2{,}407$ reconstructed episodes from $30$ participants, of which $2{,}369$ were retained after cleaning. For each instruction, the model answers six questions covering object category, color, shape, local position, global position, and task type. Two researchers independently scored each response and reached consensus through discussion (initial Cohen's $\kappa=0.92$). We then compared conditions using generalized estimating equations with Benjamini-Hochberg-corrected post hoc tests.
 
The overall modeling process consists of three stages. As a foundation, we first develop a gaze-alignment model to identify when the user is most likely attending to the target. The model segments each episode into $1$\,s windows with a $0.1$\,s step, extracts seven behavioral features, and combines an LSTM and XGBoost regressor through a small MLP to select the highest-scoring window. The resulting gaze estimate achieves a median localization error of $0.06$\,m, compared with $0.51$\,m over the full instruction and a $0.03$\,m oracle optimum, and is used as the gaze cue in the subsequent stages.
 
Stage 1 systematically compares key design choices using a fully crossed $3\times2\times3$ design over camera perspective (user / robot / distributed), temporal strategy (all frames / single target-attended frame), and gaze integration (no gaze / gaze visualization / patch-level weighting), resulting in $18$ configurations. We compare an untuned LLaVA-NeXT-Interleave-Qwen-7B \cite{ref26}, its LoRA-adapted version (rank 16, $\alpha=32$, on a 4-bit quantized backbone), and GPT-4o \cite{ref33}. Gaze \emph{visualization} renders the mean gaze point as a cyan ring, whereas \emph{patch-level weighting} modulates visual patch features using a gaze heatmap, with $w_i = 0.6 + 0.4\,(\min(2\hat{g}_i,1))^{0.75}$.
 
Stage 2 combines the strengths identified in Stage 1 into a hybrid design that retains the full frame sequence while applying gaze visualization only to the predicted target-attended frame. We also test category-reweighted fine-tuning that emphasizes the most error-prone categories, including cylindrical shape and middle/right relative positions.
 
Stage 3 evaluates virtual-to-physical transfer. We collected physical-world data using a Pupil Neon eye tracker, a wrist-mounted HTC Vive Tracker, two 1080p webcams, and WhisperX. Six participants completed $81$ trials each across near, medium, and far distances, with $472$ of $486$ trials retained. The hybrid model, adapted only on reconstructed virtual data, was applied directly to the physical dataset without in-domain training to assess transferable adaptation. 

% \begin{table}[t]
% \caption{Key accuracy across stages: the hybrid model in the virtual
% environment (Stage~2) and its transfer to the physical environment (Stage~3),
% against the untuned base model. $^{*}$ marks the only non-significant
% base-vs-LoRA difference ($p=.264$); all others $p<.001$.}
% \label{tab:results}
% \centering
% \begin{tabular}{lccc}
% \toprule
%  & Virtual & \multicolumn{2}{c}{Physical} \\
% \cmidrule(lr){2-2}\cmidrule(lr){3-4}
% Question type & Hybrid & Base & LoRA \\
% \midrule
% Object type     & .850 & .725 & \textbf{.820} \\
% Color           & .812 & .415 & \textbf{.551} \\
% Shape           & .575 & .328 & \textbf{.519} \\
% Local position  & .687 & .356 & \textbf{.716} \\
% Global position & .979 & .604 & \textbf{.769} \\
% Task type       & .784 & .841 & .860$^{*}$ \\
% \bottomrule
% \end{tabular}
% \end{table}

\begin{table*}[!t]
\caption{Key accuracy across stages.}
\label{tab:results}
\centering
\footnotesize\setlength{\tabcolsep}{4pt}
\begin{tabular}{lccccccc}
\toprule
 & \multicolumn{3}{c}{Stage 1 (Virtual environment)} & \multicolumn{2}{c}{Stage 2 (Virtual environment)} & \multicolumn{2}{c}{Stage 3 (physical environment)} \\
\cmidrule(lr){2-4}\cmidrule(lr){5-6}\cmidrule(lr){7-8}
Question type & Base & GPT-4o & Fine-tuned & Hybrid & Training Opt. & Base & LoRA \\
\midrule
Object type &.581 &.716 &.814 &.850 &.852 &.725 &.820 \\
Color &.494 &.658 &.820 &.812 &.805 &.415 &.551 \\
Shape &.323 &.308 &.552 &.575 &.581 &.328 &.519 \\
Local position &.115 &.558 &.646 &.687 &.696 &.356 &.716 \\
Global position &.233 &.354 &.981 &.979 &.979 &.604 &.769 \\
Task type &.710 &.962 &.768 &.784 &.774 &.841 &.860 \\
\bottomrule
\end{tabular}
\end{table*}
 
\section*{Results}
For Stage 1, the adapted model significantly outperformed both the untuned base model and GPT-4o on target-related questions, while GPT-4o performed best only on task type (Table~\ref{tab:results}). Using \emph{all frames} also outperformed the single target-attended frame across all question types. Camera view affected color and position accuracy: robot and distributed views performed better for color and global position, while the distributed view was best for local position. Direct gaze visualization reduced accuracy for object type, color, and shape, with only a non-significant advantage for local position. Error analysis identified cylindrical shape and middle/right relative-position categories as the main failure modes.
 
In Stage~2, the hybrid design showed the most balanced performance across question types: no alternative significantly outperformed it, and all significant pairwise differences favored the hybrid approach. Additional loss reweighting yielded no significant improvement, suggesting that the remaining errors were likely driven more by intrinsic visual ambiguity than by insufficient emphasis on difficult question types.
 
In Stage~3, when evaluated directly on physical-world data, the LoRA-adapted model significantly outperformed the untuned base model on all attribute- and location-related questions (Table~\ref{tab:results}), with the largest improvement observed for local position. Comparing performance across domains, the adapted model achieved broadly comparable mean accuracy on virtual and physical data for most question types, although color and global position exhibited the largest sim-to-real gaps.

\section*{Discussion}
Our findings highlight three broader implications for multimodal grounding in embodied interaction. First, task-specific adaptation appears important for grounding partial language in human behavioral context. The adapted model substantially outperformed both its untuned base and GPT-4o on target-related questions, suggesting that general visual-language capability alone does not fully capture how users naturally refer to objects during interaction. Effective grounding therefore requires not only strong perceptual and linguistic representations, but also exposure to interaction-specific patterns that connect incomplete language with behavioral cues. Second, gaze should be treated as a task-dependent source of information rather than a uniformly beneficial modality. Although gaze provides useful spatial evidence about the intended referent, directly rendering it into the visual input can interfere with attribute recognition by occluding or altering relevant visual details. The hybrid design addresses this trade-off by using gaze selectively while preserving most of the original visual evidence. More generally, this suggests that multimodal cues should complement existing perceptual information rather than overwrite it. The consistent advantage of retaining multiple frames further indicates that grounding often depends on evidence distributed across time, especially when the target is briefly visible, small, or partially occluded.
 
The physical-environment evaluation provides preliminary evidence that adaptation learned from reconstructed virtual data can transfer to real interactions. The strong improvement in local-position grounding suggests that the model learned relative referential relationships among nearby objects that remain comparatively stable across environments. In contrast, the larger gaps for color and global position likely reflect their greater sensitivity to differences in visual appearance, lighting, and scene-specific spatial structure. These findings support virtual reconstruction as a scalable source of behavior-grounded training data, while also indicating that improved rendering, greater scene variation, domain randomization, or limited physical-domain adaptation may further strengthen sim-to-real transfer.
 
\section*{Conclusion}
This study presents a gaze-aware VLM framework for multimodal object grounding in human-robot interaction. The work systematically examines key design choices, introduces a hybrid gaze-integration strategy, and demonstrates preliminary virtual-to-physical transfer. These findings highlight the value of selectively integrating behavioral cues and may help advance the development of more effective, scalable, and interaction-aware grounding systems for embodied robots.


\begin{thebibliography}{9}
\bibitem{ref20} L. Jia, M. Chang, Y. Liu, and N. Du, ``How humans naturally refer to targets: understanding multimodal instruction patterns in HRI,'' in \emph{Proc. CHI}, 2026.
\bibitem{ref24} J. Lee \emph{et al.}, ``GazePointAR: a context-aware multimodal voice assistant for pronoun disambiguation in wearable AR,'' in \emph{Proc. CHI}, 2024.
\bibitem{ref31} E. Menendez \emph{et al.}, ``SemanticScanpath: combining gaze and speech for situated human-robot interaction using LLMs,'' \emph{arXiv:2503.16548}, 2025.
\bibitem{ref26} F. Li \emph{et al.}, ``LLaVA-Interleave: tackling multi-image, video, and 3D in large multimodal models,'' in \emph{Proc. ICLR}, 2025.
\bibitem{ref33} OpenAI, ``GPT-4o system card,'' Tech. Rep., 2024.
\end{thebibliography}
\end{document}